\documentclass[10pt,twocolumn,letterpaper]{article}

\usepackage{float}
\usepackage[pagenumbers]{cvpr} 

\definecolor{cvprblue}{rgb}{0.21,0.49,0.74}
\usepackage[pagebackref,breaklinks,colorlinks,allcolors=cvprblue]{hyperref}

\def\confName{CVPR}
\def\confYear{2027}

\title{HO4RT: Entity-Aware 4D Reconstruction of Egocentric Hand-Object Interactions}

\author{%
  Liang Guo\textsuperscript{1}\quad
  Lanbo Xu\textsuperscript{1}\quad
  Cheng Wang\textsuperscript{2*}\quad
  Caigui Jiang\textsuperscript{1*}\\[0.3em]
  {\normalsize \textsuperscript{1}Xi'an Jiaotong University} \ \ 
  {\normalsize \textsuperscript{2}University of East Anglia}\\[0.3em]
  {\small \textsuperscript{*}Corresponding authors}%
}

\begin{document}

\maketitle
\begin{abstract}
Egocentric videos of hand-object interaction show how people manipulate objects, but recovering temporally consistent 3D trajectories of surface points from them is difficult: monocular depth is ambiguous, hands and objects repeatedly occlude each other, and a hand and the object it holds can move differently even where they touch. General-purpose 4D point trackers decode each query point independently from shared video features. They do not know whether a point lies on the hand or on the object, and they do not use the motion of nearby points when the point itself is hidden. We present HO4RT, a 4D reconstruction framework for egocentric hand-object interaction that addresses both limitations. First, an entity-aware decoder adds a learned hand/object/background embedding to each 3D query, so that a single decoder can predict different motions for adjacent points on different entities. Second, a two-step refinement corrects each predicted position, first with image evidence sampled at the target frame, and then with local SE(3) motion bases fitted to the trajectories of neighboring support points on the same entity. A learned gate controls how much of the motion-based correction is applied, and because the bases are local, no single rigid motion is imposed on an object. HO4RT achieves high-quality motion reconstruction across diverse hand-object interaction scenarios, reducing end-point error by over 10\% compared to the baselines while maintaining clear semantic distinctions between hands and objects.\url{https://ho4rt.github.io/}

\end{abstract}

\section{Introduction}
\label{sec:intro}


Egocentric videos of hand-object interaction (HOI)~\cite{damen2020epic,liu2024taco,liu2022hoi4d,chao2021dexycb,banerjee2025hot3d,kwon2021h2o} record how people manipulate objects, and are a natural data source for visual understanding and robot skill learning. However, monocular RGB videos only provide 2D projections of a dynamic 3D world, making it difficult to directly recover the trajectories of physical points. Recent feed-forward reconstruction methods recover accurate geometry from monocular video, but their per-frame point clouds carry no correspondence across frames, and therefore do not give the motion of any particular physical point.

4D point tracking provides this correspondence: given a query point, it predicts the 3D position of the same physical point at any other time, in a common coordinate system. Recent feed-forward geometry models, including VGGT~\cite{wang2025vggt}, Pi3~\cite{pi3}, and Depth Anything 3~\cite{DA3}, have advanced 3D geometry recovery, while D4RT~\cite{zhang2026efficiently} and 4RC~\cite{4RC} have established query-based 4D reconstruction. In particular, Point4D~\cite{point4d} replaces the 2D pixel query with a 3D spatial query, which makes prediction less dependent on the point being visible and enables long-range tracking. However, these general-purpose methods decode every query independently: the prediction for a point depends on its own query feature and the shared video features, but not on which entity the point belongs to or on how its neighbors move.

Independent decoding causes two problems in hand-object interaction. First, hands and objects touch and occlude each other, so points that are close in space may lie on different entities and move differently; near contact regions, a tracker with no notion of entity tends to mix the two motions. Second, an occluded point has no direct image evidence at the target frame, although nearby points on the same entity are often still visible and move coherently with it. This coherence is local: the screen and the base of a laptop each move rigidly, but with different motions, so one rigid transformation per object is not enough. A tracker for hand-object interaction should therefore know which entity each point belongs to, and should use the motion of nearby points on that entity.

We propose HO4RT, which adds both capabilities to the 3D-query formulation of Point4D~\cite{point4d}. First, each query carries a learned embedding of its entity label (hand, object, or background), taken from a segmentation mask, so that a shared decoder can predict different motions for adjacent points on different entities. Second, the decoded trajectories are refined in two steps. An observation step corrects each predicted position using image features and depth sampled where the point projects into the target frame. A motion step then tracks a sparse set of support points, fits local SE(3) motion bases to the support trajectories of the same entity, and moves each query point with a weighted combination of these bases. A learned gate controls how much of this motion-based correction is applied, which limits the effect of unreliable support. Restricting support to the same entity reduces the leakage of hand motion into object points near contact, and using several local bases allows the parts of an articulated object to move differently.
We evaluate HO4RT on rigid and articulated hand-object interaction scenarios, as well as cross-dataset settings on ADT~\cite{koppula2024tapvid,pan2023aria} and ARCTIC~\cite{fan2023arctic}. Across all four evaluation settings, HO4RT achieves the lowest EPE among the compared baselines, reducing EPE by over 10\% relative to the baseline while maintaining clear semantic distinctions between hands and objects.

Our main contributions are summarized as follows:

\noindent\textbf{1. Entity-aware 4D trajectory decoding.}
We add an entity embedding (hand, object, or background) to each 3D query, which lets a single decoder predict different motions for spatially adjacent points on different entities.

\noindent\textbf{2. Local motion-supported trajectory refinement.}
We refine the decoded trajectories with target-frame observations and with local SE(3) motion bases fitted to same-entity support trajectories, fused through a learned gate. No global rigid-body assumption is made.

\noindent\textbf{3. Evaluation on HOI scenarios.}
We evaluate our method across rigid, articulated, and cross-dataset hand-object interaction scenarios, analyze the contributions of individual components through ablation studies, and address the underrepresentation of frequent occlusions in existing 4D reconstruction evaluations.

\section{Related Work}
\label{sec:Related Works}

\subsection{3D Scene Reconstruction}
\label{sec:related_3d_reconstruction}

Recent feed-forward visual geometry models have advanced 3D scene reconstruction from images. DUSt3R~\cite{dust3r} and MonST3R~\cite{zhang2025monst3r} predict 3D point maps for static and dynamic scenes, respectively, while VGGT~\cite{wang2025vggt} jointly estimates camera parameters and depth. Pi3~\cite{pi3} introduces a permutation-equivariant geometric representation, and Depth Anything 3 (DA3)~\cite{DA3} exploits depth and ray prediction for multi-view-consistent geometry. To process continuous videos, CUT3R~\cite{cut3r} maintains a recurrent scene state, while TTT3R~\cite{chen2026ttt3r} and PAS3R~\cite{xu2026pas3r} use adaptive memory updates to improve long-sequence reconstruction. These methods recover geometry, but they are not designed to predict persistent trajectories of physical points.

For egocentric dynamic scenes, EgoMono4D~\cite{yuan2025self} recovers dense 3D point-cloud sequences from monocular videos. WHOLE~\cite{whole}, ArtHOI~\cite{wang2026arthoi}, HOLD~\cite{fan2024hold}, BIGS~\cite{on2025bigs}, MagicHOI~\cite{wang2025magichoi}, and CARI4D~\cite{xie2026cari4d} further investigate joint reconstruction of hands/humans and interacting objects. These methods reconstruct the shape and pose of hands and objects, whereas we track temporally consistent 3D point trajectories during hand-object interactions.


\subsection{3D Point Tracking}
\label{sec:related_3d_point_tracking}

Unlike scene reconstruction, 3D point tracking establishes persistent cross-frame correspondences for physical points,  extending 2D tracking~\cite{karaev2025cotracker3,doersch2023tapir,PIPs,OmniMotion,karaev2024cotracker} into 3D space. SpatialTracker~\cite{xiao2024spatialtracker} lifts 2D queries into 3D with monocular depth and iteratively estimates their trajectories. SpatialTrackerV2~\cite{xiao2025spatialtrackerv2} integrates scene geometry with camera and object motion in a feed-forward framework. DELTA~\cite{ngo2025delta} achieves efficient dense 3D tracking
through global-local attention and coarse-to-fine prediction. MVTracker~\cite{rajivc2025multi} exploits multi-view
3D features and neighborhood correlations for long-range point tracking. TAPIP3D~\cite{zhang2026tapip3d} employs camera-motion compensation and 3D neighborhood attention; Dynamic 3D Gaussians~\cite{luiten2024dynamic3dgs} and DynOMo~\cite{seidenschwarz2025dynomo} recover tracks from persistent Gaussian representations, while TrackEverything~\cite{jain2026trackeverything} scales dense tracking through spatial deduplication.

These methods demonstrate the benefit of geometric and motion priors for tracking, but primarily address general dynamic scenes. They rarely explicitly condition motion prediction on hand-object entity semantics, which can help distinguish spatially adjacent points belonging to different entities near contact and occlusion boundaries.

\subsection{4D Reconstruction}
\label{sec:related_4d_reconstruction}

Feed-forward 4D reconstruction extends geometric recovery to dynamic scenes. Any4D~\cite{karhade2026any4d} separates geometry and motion factors, while V-DPM~\cite{V-DPM} extends static point maps to dynamic point maps. D4RT~\cite{zhang2026efficiently} directly predicts 3D positions using source pixels, target times, and camera-coordinate queries; 4RC~\cite{4RC} supports arbitrary spatiotemporal queries after a single encoding. OmniX~\cite{jiang2026omnix} constructs dense trajectory fields from compact dynamic tokens, whereas SM4RT~\cite{lin2026sm4rt} represents scene motion using multiple $SE(3)$ motion bases and association weights, demonstrating the value of structured motion representations.

Point4D~\cite{point4d} extends 2D pixel queries to 3D spatial queries, reducing dependence on query-point visibility and supporting long-term tracking through cross-clip propagation. However, its decoder treats every query independently: it uses neither the entity a point belongs to nor the motion of neighboring trajectories. HO4RT builds on this query formulation and incorporates entity-aware decoding and local motion-supported refinement for complex hand-object interactions.

\section{Method}

\subsection{Problem Formulation and Overview}
\label{sec:problem_overview}

During inference, given an egocentric RGB video $\mathcal{V}=\{I_t\}_{t=0}^{T-1}$ of length $T$, we obtain hand-object segmentation masks $\mathcal{M}=\{M_t\}_{t=0}^{T-1}$ using SAM3~\cite{carion2026sam}. Our goal is to recover continuous 3D trajectories of physical points during hand-object interactions. We cast this as query-based prediction: for each query point, the model predicts its 3D position at an arbitrary target time. 

\begin{figure*}[!ht]
\centering
\includegraphics[width=7in]{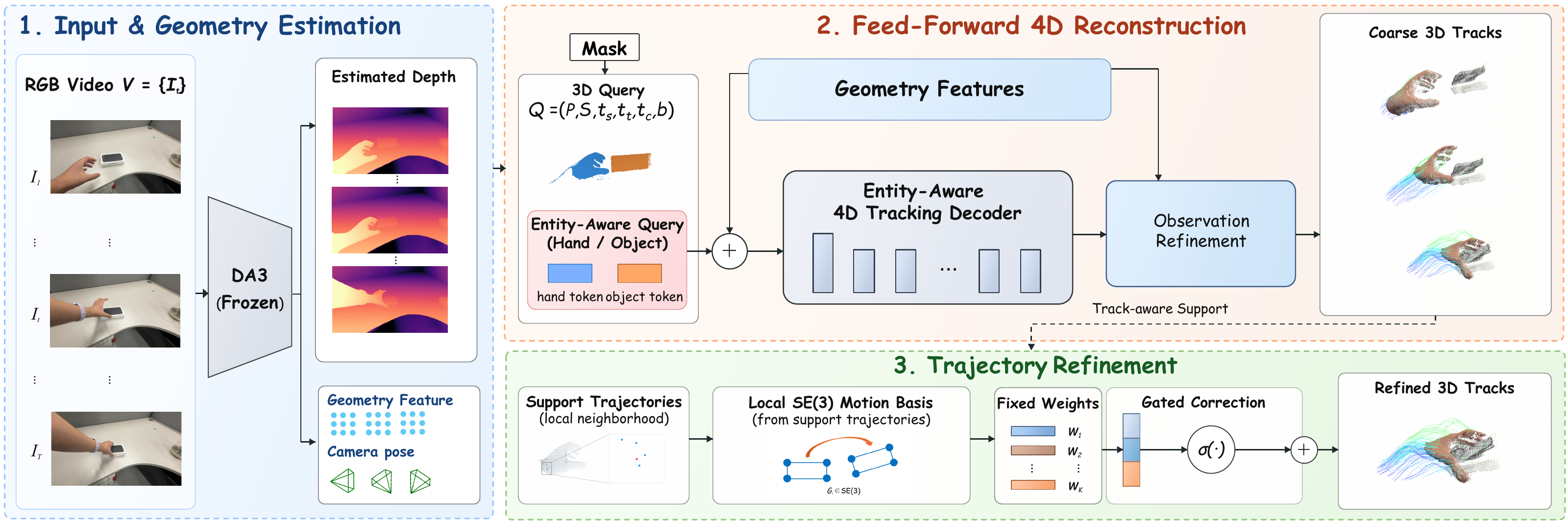}
\hfil

\caption{Overview of the proposed HO4RT framework.
Given an egocentric RGB video and hand-object segmentation masks,
a frozen Depth Anything 3 (DA3) backbone extracts geometric
features and estimates depth and camera parameters.
An Entity-Aware 4D Tracking Decoder incorporates hand-object
semantics into 3D queries, followed by observation-guided
refinement to obtain initial 3D trajectories.
These trajectories are further used to construct local motion
support and estimate motion bases.
Finally, query-specific motion-basis weights and adaptive
gated corrections produce the refined 3D trajectories.}
\label{pipeline}
\end{figure*}

Because hands and objects frequently occlude each other, we adopt the 3D query formulation of Point4D~\cite{point4d}, which decouples trajectory queries from image-plane visibility and supports long-range tracking. We extend each query with an entity label, giving $q_i=\left(\mathbf{p}_i^s,\mathcal{S}_i,t_s,t_t,t_c,b_i\right)$,  where $\mathbf{p}_i^s\in\mathbb{R}^3$ denotes the 3D position of the query point at the source time $t_s$, $\mathcal{S}_i$ is its visual descriptor, $t_t$ denotes the target physical time, $t_c$ specifies the camera coordinate frame in which the output 3D position is expressed, and $b_i\in\{\mathrm{Background},\mathrm{Object},\mathrm{Hand}\}$ is the introduced entity-semantic label. For each query, the model predicts the 3D position $\hat{\mathbf{p}}_i^{t_c}(t_t)$ of the corresponding physical point at the target time. By varying the target time, we can recover its complete 3D motion trajectory.

As illustrated in Fig.~\ref{pipeline}, HO4RT consists of two main components. First, the \emph{Entity-Aware 4D Tracking Decoder} incorporates entity semantics into 3D queries and predicts initial 3D trajectories using spatiotemporal video features. Second, the \emph{Observation- and Motion-Guided Trajectory Refinement} combines target-frame visual observations with motion information from neighboring support points to refine the initial trajectories, providing additional local motion priors for trajectory prediction. The entire framework employs a frozen Depth Anything 3 (DA3)~\cite{DA3} backbone for visual geometry estimation. It uses the depth, camera parameters, and geometric features predicted from RGB videos to construct 3D queries and establish a unified reference coordinate system.



\subsection{Entity-Aware 4D Tracking Decoder}
\label{sec:entity_aware_tracking_decoder}

Spatially adjacent hand and object surface points may exhibit different motion patterns during interaction. We therefore
incorporate entity semantics into 3D queries to condition a shared trajectory decoder.

\noindent\textbf{Geometry-Aware Query Initialization.}
Given a query pixel $\mathbf{u}_i=(u_i,v_i)$ at source time $t_s$, we obtain its 3D position $\mathbf{p}_i^s$ from
DA3-predicted geometry. We use the first-frame camera coordinate system as a common reference for cross-frame motion modeling, without relying on ground-truth camera calibration.

\noindent\textbf{Entity-Aware Query Embedding.}
We assign each query an entity label $b_i$ from the source-frame segmentation mask and add a learnable embedding
$E_b(\cdot)$ to its original 3D query features:
\begin{equation}
    \mathbf{q}_i^e
    =
    \mathbf{q}_i^{3D} + E_b(b_i),
    \label{eq:ho4rt_entity_embedding}
\end{equation}
where $\mathbf{q}_i^{3D}$ is constructed from the 3D position, visual descriptor, and temporal information.

\noindent\textbf{Entity-Conditioned Trajectory Decoding.} We employ a query-based trajectory decoder that updates entity-aware queries by cross-attending to spatiotemporal video features:
\begin{equation}
    \hat{\mathbf{p}}_i^0(t_t)
    =
    D_\theta(\mathbf{q}_i^e,\mathcal{F}),
    \label{eq:ho4rt_initial_prediction}
\end{equation}
where $\mathcal{F}$ denotes video features extracted by the visual backbone, and $D_\theta$ is the trajectory decoder.
Entity labels also provide semantic conditioning for subsequent local support-point association.

\subsection{Observation- and Motion-Guided Trajectory Refinement}
\label{sec:trajectory_refinement}

Although the entity-aware tracking decoder predicts 3D motion trajectories, depth ambiguity in monocular videos and frequent hand-object occlusions still cause localization errors. We therefore refine the initial trajectories by combining target-frame visual observations with local motion cues.

\noindent\textbf{Observation-Guided Trajectory Refinement.}
To reduce localization errors, we project the predicted 3D positions into the target frame and extract local visual features, predicted depth, and entity-mask information around the projected locations. These observations are combined with the decoded query features to predict a 3D position correction:
\begin{equation}
    \hat{\mathbf{p}}_i^{\mathrm{obs}}(t)
    = \hat{\mathbf{p}}_i^{0}(t)
    + f_{\mathrm{obs}}\!\left(\mathbf{h}_i,\mathbf{o}_i^t\right),
    \label{eq:ho4rt_observation_refinement}
\end{equation}
where $\mathbf{h}_i$ denotes the decoded query feature, $\mathbf{o}_i^t$ represents the local target-frame observations, and $f_{\mathrm{obs}}$ is a learnable residual prediction function. This module refines the initial trajectories using target-frame visual and geometric cues.

\noindent\textbf{Motion-Guided Trajectory Refinement.}
When a query point is occluded, its direct visual observations may become unreliable, while neighboring physical points
of the same entity can still provide useful motion cues. We first sample support points within the hand-object entity
masks and predict their cross-frame 3D trajectories using the complete observation-refined tracking model. For each query, we construct a local support set based on entity semantics and spatial proximity in the reference space, and filter unreliable supports using prediction reliability and geometric consistency. Inspired by structured motion representations in prior work~\cite{wang2025shape,lei2025mosca,lin2026sm4rt,teed2021raft}, we estimate local SE(3) motion bases from entity consistent support trajectories through robust Kabsch alignment.
\begin{equation}
    \mathbf{G}_k(t)\in\mathrm{SE}(3),
    \label{eq:ho4rt_local_basis}
\end{equation}
where $\mathbf{G}_k(t)$ denotes the rigid transformation of the $k$-th local motion basis from the reference time to
time $t$. To capture motion patterns across different regions, we employ multiple local motion bases and learn association weights between each query point and these bases. For query point $i$, the composed motion is defined as
\begin{equation}
    \mathbf{G}_i(t)
    = \operatorname{Exp}\!\left(
        \sum_{k=1}^{B}a_{ik}\operatorname{Log}\!\left(\mathbf{G}_k(t)\right)
      \right),
    \label{eq:ho4rt_composed_motion}
\end{equation}
where $a_{ik}$ denotes a learnable motion-basis association weight that remains fixed across target times.

Using the composed motion, we propagate each query point from the source time to the target time. To maintain consistent
reference geometry between motion estimation and trajectory propagation, we use the source-time 3D position predicted by the observation-refined tracking model rather than the original depth-backprojected position. The resulting motion candidate at the target time is given by
\begin{equation}
    \hat{\mathbf{p}}_i^{\mathrm{mot}}(t_t)
    = \mathbf{G}_i(t_t)\mathbf{G}_i(t_s)^{-1}
      \hat{\mathbf{p}}_i^{\mathrm{obs}}(t_s).
    \label{eq:ho4rt_motion_candidate}
\end{equation}

We then combine this motion candidate with the target-frame observation-refined prediction to estimate a bounded motion residual, and refine the base trajectory through adaptive gating:
\begin{equation}
    \hat{\mathbf{p}}_i(t_t)
    = \hat{\mathbf{p}}_i^{\mathrm{obs}}(t_t)
      + g_i\Delta\mathbf{p}_i^{\mathrm{mot}},
    \label{eq:ho4rt_gated_fusion}
\end{equation}
where $g_i$ controls the contribution of the local motion correction, and $\Delta\mathbf{p}_i^{\mathrm{mot}}$ is a bounded residual predicted from the local motion candidate and query features.

\subsection{Training Objectives}
\label{sec:training_strategy}

HO4RT is trained in two stages with the DA3~\cite{DA3} backbone kept frozen throughout. We first jointly optimize the Entity-Aware 4D Tracking Decoder and observation refinement module to obtain a base trajectory predictor. We then freeze the base tracker and train the motion refinement module using its predicted query and support trajectories.

\noindent\textbf{Trajectory Supervision.}
Following Point4D~\cite{point4d}, we supervise 3D trajectory predictions with point, confidence, and 2D reprojection losses:
\begin{equation}
\mathcal{L}_{\mathrm{track}}
= \lambda_p\mathcal{L}_{\mathrm{point}}
+ \lambda_c\mathcal{L}_{\mathrm{conf}}
+ \lambda_{2D}\mathcal{L}_{2D}.
\label{eq:ho4rt_track_loss}
\end{equation}
These terms supervise 3D localization, prediction confidence, and reprojection consistency, respectively. We additionally retain visibility supervision for the base tracker.

\noindent\textbf{Motion Candidate Supervision.}
During motion refinement, local motion candidates are estimated from neighboring support trajectories and fused with base predictions through adaptive gating. Since small gating values may attenuate gradients to the motion candidate branch, we directly supervise the candidate positions before gated fusion and correction clipping:
\begin{equation}
\mathcal{L}_{\mathrm{candidate}}
= \frac{1}{|\Omega_s|}
\sum_{(i,t)\in\Omega_s}
\left\|\mathbf{X}_i^{\mathrm{cand}}(t)-\mathbf{X}_i^{*}(t)\right\|_1.
\label{eq:ho4rt_candidate_loss}
\end{equation}
Where, $\Omega_s$ contains query-time pairs with valid 3D supervision and available motion support, and $\mathbf{X}_i^{\mathrm{cand}}(t)$ denotes the predicted motion candidate. The overall refinement objective is
\begin{equation}
\mathcal{L}_{\mathrm{refine}}
= \mathcal{L}_{\mathrm{track}}
+ \lambda_{\mathrm{cand}}\mathcal{L}_{\mathrm{candidate}}.
\label{eq:ho4rt_refine_loss}
\end{equation}
\section{Experiments}

\begin{table*}[t]
\centering
\caption{
Comparison with state-of-the-art methods on hand--object interactions, covering rigid and articulated scenarios as well as cross-dataset evaluation.
Rigid interaction sequences are drawn from HOI4D~\cite{liu2022hoi4d} and TACO~\cite{liu2024taco}, while articulated (hinged) sequences are drawn from HOI4D.
Cross-dataset evaluation is conducted on ARCTIC~\cite{fan2023arctic} and the hand--object interaction subset of TAPVid-3D Aria Digital Twin (ADT)~\cite{koppula2024tapvid,pan2023aria}.
EPE is reported in mm, while APD scores are in \%.
\textbf{Bold} and \underline{underlined} values denote the best and second-best results in each column, respectively.
Open-D4RT is an independent reimplementation by the RHOS team based on the D4RT paper, rather than the original D4RT implementation.
}
\label{tab:ho4rt_all_comparisons}
\begingroup
\setlength{\tabcolsep}{2.3pt}
\renewcommand{\arraystretch}{1.08}
\newcommand{\hoBest}[1]{\textbf{#1}}
\newcommand{\hoSecond}[1]{\underline{#1}}
\resizebox{\textwidth}{!}{%
\begin{tabular}{@{}l*{16}{c}@{}}
\toprule[1.1pt]
\textbf{Method}
& \multicolumn{4}{c}{\textbf{Rigid~\cite{liu2022hoi4d,liu2024taco}}}
& \multicolumn{4}{c}{\textbf{Articulated~\cite{liu2022hoi4d}}}
& \multicolumn{4}{c}{\textbf{ADT~\cite{koppula2024tapvid,pan2023aria}}}
& \multicolumn{4}{c}{\textbf{ARCTIC~\cite{fan2023arctic}}} \\
\cmidrule(lr){2-5}\cmidrule(lr){6-9}\cmidrule(lr){10-13}\cmidrule(lr){14-17}
& EPE$\downarrow$ & EPE-Inv$\downarrow$ & APD-P$\uparrow$ & APD-M$\uparrow$
& EPE$\downarrow$ & EPE-Inv$\downarrow$ & APD-P$\uparrow$ & APD-M$\uparrow$
& EPE$\downarrow$ & EPE-Inv$\downarrow$ & APD-P$\uparrow$ & APD-M$\uparrow$
& EPE$\downarrow$ & EPE-Inv$\downarrow$ & APD-P$\uparrow$ & APD-M$\uparrow$ \\
\midrule[0.7pt]
\multicolumn{17}{@{}l}{\textbf{3D Point Tracking}} \\
\addlinespace[1pt]
TrackEverything~\cite{jain2026trackeverything}
& \hoSecond{33.952} & \hoSecond{44.600} & \hoSecond{23.591} & \hoSecond{57.255}
& 24.448 & 28.609 & 33.533 & 61.069
& 223.834 & 326.592 & \hoBest{25.957} & \hoSecond{43.717}
& 72.539 & 86.717 & \hoBest{4.386} & \hoSecond{33.010} \\
SpaTrackerV2~\cite{xiao2025spatialtrackerv2}
& 38.523 & 53.367 & 20.352 & 52.908
& 26.345 & 32.563 & 31.883 & 59.263
& 175.905 & 280.256 & 23.066 & 42.344
& 71.202 & 90.318 & 3.582 & 31.821 \\
\midrule[0.7pt]
\multicolumn{17}{@{}l}{\textbf{Feed-Forward 4D}} \\
\addlinespace[1pt]
Point4D~\cite{point4d}
& 36.863 & 49.556 & 19.666 & 53.018
& \hoSecond{19.648} & \hoSecond{23.115} & \hoSecond{39.554} & \hoSecond{67.540}
& \hoSecond{141.576} & \hoSecond{215.342} & 19.426 & 38.722
& \hoSecond{66.542} & \hoSecond{81.236} & 3.880 & 32.027 \\
Open-D4RT$*$~\cite{zhang2026efficiently}
& 46.163 & 61.907 & 16.184 & 46.247
& 22.231 & 31.328 & 37.829 & 66.230
& 225.051 & 362.160 & 8.585 & 22.618
& 67.826 & 84.018 & 3.163 & 30.579 \\
OmniX~\cite{jiang2026omnix}
& 40.852 & 56.150 & 18.809 & 50.793
& 26.175 & 30.588 & 31.080 & 56.727
& 173.952 & 275.139 & 19.186 & 36.401
& 83.963 & 110.141 & 3.182 & 27.007 \\
SM4RT~\cite{lin2026sm4rt}
& 40.563 & 54.489 & 16.399 & 48.074
& 24.625 & 28.799 & 33.084 & 59.769
& 172.021 & 228.366 & 10.542 & 24.314
& 80.750 & 104.624 & 2.550 & 27.527 \\
V-DPM~\cite{V-DPM}
& 36.592 & 47.356 & 19.507 & 52.379
& 20.812 & 27.955 & 39.013 & 67.104
& 211.107 & 295.713 & 6.316 & 18.114
& 74.714 & 95.088 & 2.640 & 28.169 \\
Any4D~\cite{karhade2026any4d}
& 57.641 & 74.267 & 7.937 & 33.642
& 36.507 & 42.335 & 21.786 & 44.293
& 194.176 & 277.750 & 4.348 & 15.556
& 103.294 & 133.339 & 1.394 & 18.880 \\
\midrule[0.7pt]
\textbf{HO4RT (Ours)}
& \hoBest{29.118} & \hoBest{39.077} & \hoBest{25.097} & \hoBest{60.558}
& \hoBest{15.336} & \hoBest{20.095} & \hoBest{51.520} & \hoBest{80.149}
& \hoBest{103.227} & \hoBest{129.336} & \hoSecond{25.267} & \hoBest{44.633}
& \hoBest{58.913} & \hoBest{74.389} & \hoSecond{4.144} & \hoBest{34.227} \\
\bottomrule[1.1pt]
\end{tabular}%
}
\endgroup
\vspace{-2mm}
\end{table*}

\begin{figure*}[t]
\centering
\includegraphics[width=\textwidth]{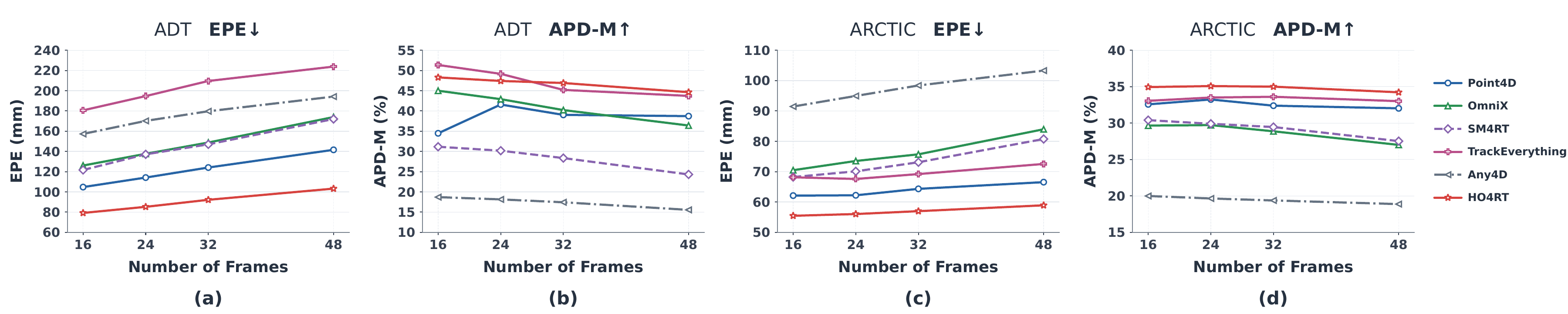}
\hfil

\caption{Tracking performance across different sequence lengths on ADT and ARCTIC. We report the End-Point Error (EPE, mm, ↓) and Average Percentage of Points within Distance Thresholds (APD-M, \% , ↑) for sequences of 16, 24, 32, and 48 frames. Lower EPE and higher APD-M indicate better tracking performance.}
\label{compare_plot}
\end{figure*}

\begin{figure*}[!t]
    \centering
    \includegraphics[
        width=\textwidth,
        height=0.75\textheight,
        keepaspectratio
    ]{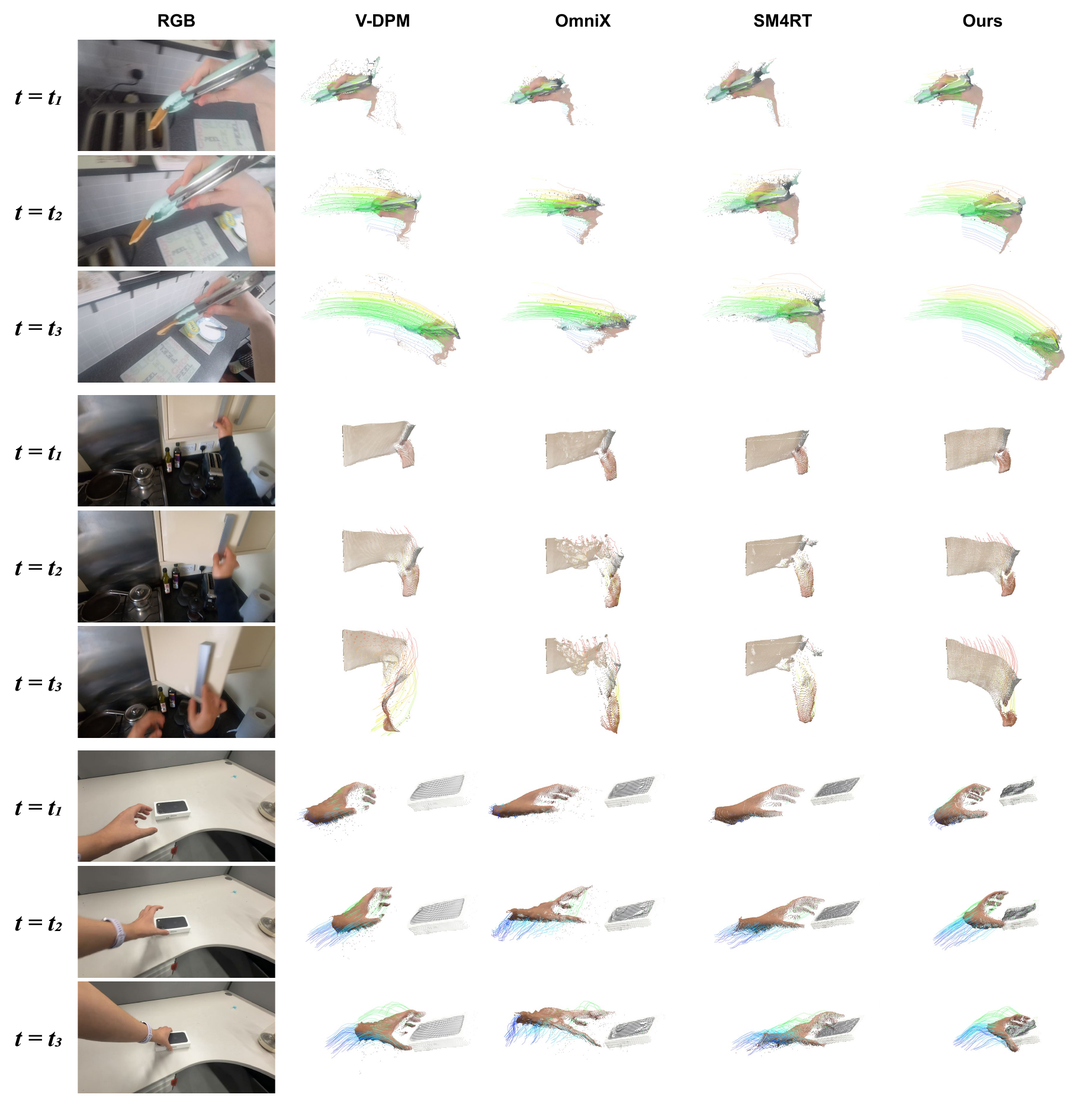}

    \caption{
       Qualitative comparison of 3D trajectories in hand-object interaction scenarios. We compare HO4RT with V-DPM~\cite{V-DPM}, OmniX~\cite{jiang2026omnix}, SM4RT~\cite{lin2026sm4rt} across three scenarios: tool manipulation, articulated cabinet opening, and object grasping. HO4RT recovers continuous 3D trajectories during tool manipulation, accurately tracks the rotational motion of the cabinet door, and maintains consistent tracking throughout the grasping process. Compared with existing methods, HO4RT produces more coherent trajectories while better preserving the local geometric structures of hands and objects.
    }
    \label{compare}
\end{figure*}

\subsection{Experimental Setting}
\label{sec:experimental_setting}

\noindent\textbf{Baselines.}
We primarily compare our method with representative feed-forward 4D reconstruction and motion estimation methods, including Point4D~\cite{point4d}, OmniX~\cite{jiang2026omnix}, SM4RT~\cite{lin2026sm4rt}, V-DPM~\cite{V-DPM}, Any4D~\cite{karhade2026any4d}, and Open-D4RT~\cite{zhang2026efficiently}, a third-party reimplementation of D4RT. These methods recover the 3D positions of physical points across time in dynamic scenes, making them closely related to our task. We also include two representative 3D point trackers, TrackEverything~\cite{jain2026trackeverything} and SpaTrackerV2~\cite{xiao2025spatialtrackerv2}. For a fair comparison, we evaluate all methods on the same video clips and query-point sets, express their predictions in a common coordinate system, and apply the same evaluation protocol.

%

\noindent\textbf{Training Details.}
We construct a training corpus of 3D hand-object trajectories using HOI4D~\cite{liu2022hoi4d}, TACO~\cite{liu2024taco}, and DexYCB~\cite{chao2021dexycb}. HOI4D provides diverse everyday object manipulation scenarios involving both rigid and articulated motions; TACO contains rich interactions between two hands, tools, and target objects; and DexYCB complements them with hand grasping and object manipulation sequences captured from multiple viewpoints. 
We use the RGB videos, camera parameters, parametric hand models~\cite{mano}, object CAD models, and frame-wise motion annotations provided by these datasets to construct temporally consistent 3D surface-point trajectories in a unified format. To cover different temporal spans, we prepare training clips of 16, 32, and 48 frames, and split the training and evaluation data by their original source sequences to prevent data leakage from overlapping clips.

We adopt a two-stage optimization strategy, keeping the DA3 visual geometry backbone frozen throughout training. In the first stage, we train the Entity-Aware 4D Tracking Decoder and the observation refinement module to obtain a base 3D trajectory predictor. Training is performed on eight NVIDIA RTX 3090 GPUs with a per-GPU batch size of 1 for 100 epochs. We use the AdamW~\cite{loshchilov2017decoupled} optimizer with a peak learning rate of $1\times10^{-4}$, following a linear warm-up and cosine decay schedule. In the second stage, we freeze the Entity-Aware 4D Tracking Decoder and the observation refinement module and optimize the local motion refinement module for 50 epochs. We again use AdamW with a peak learning rate of $1\times10^{-4}$ and the same linear warm-up and cosine decay schedule.


\noindent\textbf{Evaluation Protocol.}
We first evaluate our model on held-out splits of HOI4D~\cite{liu2022hoi4d} and TACO~\cite{liu2024taco} to assess its 3D trajectory recovery under different hand-object interactions. To further examine cross-dataset generalization, we additionally evaluate on the unseen ARCTIC~\cite{fan2023arctic} dataset and hand-object interaction clips selected from TAPVid-3D~\cite{koppula2024tapvid} Aria Digital Twin (ADT)~\cite{pan2023aria}, neither of which is used for training. In particular, ARCTIC~\cite{fan2023arctic} is used to examine generalization to unseen articulated objects and bimanual manipulation scenarios.

Following recent protocols for 4D reconstruction and 3D point tracking~\cite{4RC,V-DPM,karhade2026any4d,lin2026sm4rt,point4d}, we perform per-clip median-scale alignment between predicted and ground-truth trajectories, and report end-point error (EPE) and average percentage of points within distance thresholds (APD). EPE measures the Euclidean distance between predicted and ground-truth 3D positions. EPE-Inv denotes EPE computed over invisible points with valid 3D ground truth, measuring tracking accuracy when direct visual observations are unavailable. APD-M uses fixed metric distance thresholds, whereas APD-P converts pixel thresholds into 3D distance thresholds using ground-truth depth and camera intrinsics to evaluate 3D tracking accuracy at different depths.

Because motion in hand-object interaction is small in metric terms, we use a stricter set of metric thresholds for APD-M:
\begin{equation}
    \delta_{\mathrm{3D}}\in\{1,2,4,8\}\,\mathrm{cm}.
    \label{eq:hoi_specific_thresholds}
\end{equation}
For APD-P, we follow the standard pixel thresholds of $\{1,2,4,8,16\}$~px. EPE is computed over point-frame pairs with valid 3D ground truth, including reliably annotated occluded points, whereas APD is evaluated on visible points with valid visibility annotations.

\subsection{Comparison with the State of the Art}

\begin{table*}[t]
\centering
\caption{
Component ablation on rigid and articulated hand-object interactions.
Rigid sequences are from HOI4D and TACO, while articulated sequences
are from HOI4D. All results use 48 frames.
EPE-Inv denotes EPE on invisible points with valid 3D ground truth.
EPE metrics are in mm and APD scores in \%.
The baseline is Point4D fine-tuned on our HOI training data.
\textbf{Bold} and \underline{underlined} indicate the best
and second-best results, respectively.
}
\label{tab:ho4rt_component_ablation}

\begingroup
\setlength{\tabcolsep}{3.5pt}
\renewcommand{\arraystretch}{1.17}
\newcommand{\abOn}{\ensuremath{\checkmark}}
\newcommand{\abOff}{--}

\resizebox{\textwidth}{!}{%
\begin{tabular}{@{}ccc cccc cccc@{}}
\toprule[1.1pt]

\multicolumn{3}{c}{\textbf{Components}} &
\multicolumn{4}{c}{\textbf{Rigid Interaction}} &
\multicolumn{4}{c}{\textbf{Articulated Interaction}} \\

\cmidrule(lr){1-3}
\cmidrule(lr){4-7}
\cmidrule(lr){8-11}

\shortstack[c]{\textbf{Entity-Aware}\\\textbf{Query}} &
\shortstack[c]{\textbf{Observation}\\\textbf{Refinement}} &
\shortstack[c]{\textbf{Motion}\\\textbf{Refinement}} &

EPE $\downarrow$ &
EPE-Inv $\downarrow$ &
APD-P $\uparrow$ &
APD-M $\uparrow$ &

EPE $\downarrow$ &
EPE-Inv $\downarrow$ &
APD-P $\uparrow$ &
APD-M $\uparrow$ \\

\midrule[0.8pt]

\abOff & \abOff & \abOff &
33.873 & 44.226 & 21.780 & 55.384 &
16.561 & 21.202 & 47.222 & 76.671 \\

\abOn & \abOff & \abOff &
31.328 & 42.383 & 23.280 & 57.905 &
16.166 & 21.487 & 48.602 & 77.540 \\

\abOff & \abOn & \abOff &
31.121 & 42.328 & 23.007 & 57.824 &
15.469 & 20.630 & 50.752 & 79.874 \\

\abOn & \abOn & \abOff &
\underline{29.624} &
\underline{40.882} &
\underline{24.393} &
\underline{59.148} &
\underline{15.453} &
\underline{20.533} &
\underline{51.121} &
\underline{80.046} \\

\midrule[0.4pt]

\abOn & \abOn & \abOn &
\textbf{29.118} &
\textbf{39.077} &
\textbf{25.097} &
\textbf{60.558} &
\textbf{15.336} &
\textbf{20.095} &
\textbf{51.520} &
\textbf{80.149} \\

\bottomrule[1.1pt]
\end{tabular}%
}

\endgroup
\vspace{-2mm}
\end{table*}

\noindent\textbf{Quantitative Comparisons.}
We evaluate HO4RT on rigid interaction sequences from HOI4D~\cite{liu2022hoi4d} and TACO~\cite{liu2024taco}, articulated-object sequences from HOI4D~\cite{liu2022hoi4d}, and hand-object interaction clips from ARCTIC~\cite{fan2023arctic} and the TAPVid-3D~\cite{koppula2024tapvid} Aria Digital Twin (ADT)~\cite{pan2023aria} subset. The latter two are used to assess cross-dataset generalization. Table \ref{tab:ho4rt_all_comparisons} presents quantitative results on 48-frame clips. HO4RT achieves the best EPE, EPE-Inv, and APD-M in all four evaluation settings while remaining competitive in APD-P. Notably, HO4RT consistently outperforms other methods in EPE-Inv, which measures tracking accuracy for invisible points, demonstrating its ability to maintain accurate 3D trajectory predictions under occlusion and handle visibility changes in hand-object interactions. Fig.~\ref{compare_plot} shows tracking performance across different sequence lengths. As the sequence length increases from 16 to 48 frames, HO4RT consistently achieves the lowest EPE on both ADT~\cite{koppula2024tapvid,pan2023aria} and ARCTIC~\cite{fan2023arctic}, with a comparatively moderate increase in error, indicating stable tracking over longer sequences.

\noindent\textbf{Qualitative Comparisons.}
Fig.~\ref{compare} presents visualizations of 3D trajectories predicted by different methods in representative hand-object interaction scenes. Compared with V-DPM~\cite{V-DPM}, OmniX~\cite{jiang2026omnix}, and SM4RT~\cite{lin2026sm4rt}, HO4RT produces more coherent trajectories and better preserves the local geometry of hands and objects in the shown examples. Some competing methods exhibit scattered point clouds, dispersed trajectories, or local geometric distortions under complex motion and occlusion. In contrast, HO4RT keeps the relative position of the hand and the object consistent over time.

\subsection{Ablation Study}

\begin{figure}[h]
    \centering
    \includegraphics[width=\linewidth]{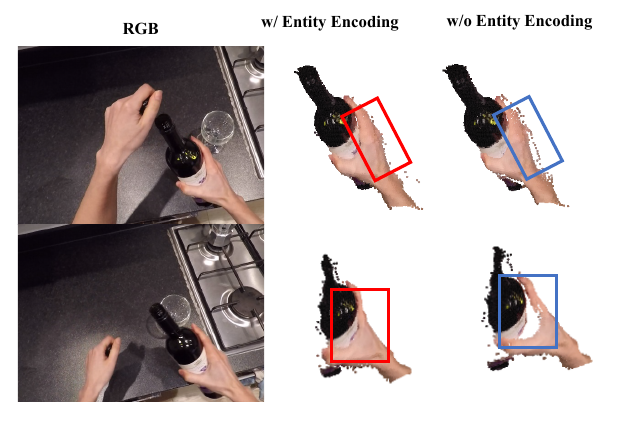}
    \caption{
        Qualitative ablation of entity-aware query encoding.
        Entity encoding improves local geometric consistency
        and reduces scattered 3D points in hand-object
        interaction regions.
    }
    \label{fig:entity_ablation}
\end{figure}

To evaluate the effectiveness of each component of HO4RT, we conduct ablation studies on rigid and articulated hand-object interaction scenarios, as shown in Table \ref{tab:ho4rt_component_ablation}. The ablation study uses Point4D fine-tuned on our HOI training data as the baseline, which explains the difference from the Point4D results in the
main comparison. Introducing either the Entity-Aware Query or Observation Refinement independently improves the tracking performance of the baseline, indicating that explicit entity semantics and target-frame visual observations provide useful information for 3D trajectory prediction. Combining these two components yields further improvements in both rigid and articulated scenarios, demonstrating the complementary benefits of entity awareness and observation-guided refinement. Building on this configuration, Motion Refinement further improves the tracking metrics, suggesting that motion information from neighboring physical points provides additional cues for independent query-based trajectory prediction. Notably, Motion Refinement yields substantially larger improvements on invisible points than on visible ones, suggesting that local motion support provides complementary cues for trajectory prediction when direct visual observations are unavailable.

\textbf{Entity-Aware Query Visualization.} Figure \ref{fig:entity_ablation} presents a qualitative comparison of 3D point cloud predictions with and without entity encoding. Entity encoding produces more coherent point distributions in hand-object interaction regions and better preserves local hand geometry. In contrast, the variant without entity encoding exhibits more scattered points and local geometric inconsistencies. These observations suggest that explicitly incorporating hand-object semantic information provides useful conditioning cues for 3D trajectory prediction, contributing to improved local geometric consistency in interaction regions.
\section{Conclusion}
\label{sec:conclusion}

We present HO4RT, an entity-aware 4D point tracking framework for egocentric hand-object interactions, addressing the challenges of frequent occlusions and distinct entity motions. Our method incorporates hand-object semantics into 3D queries and refines trajectories by combining target-frame visual observations with local motion support. Specifically, local motion bases and adaptive gating improve 3D trajectory predictions without imposing global rigidity constraints. Experiments across diverse interaction scenarios demonstrate the effectiveness of HO4RT, while ablation studies further validate the benefits of entity awareness and local motion support, particularly for tracking invisible points.

\noindent\textbf{Limitations.}
HO4RT relies on predicted geometry and still struggles to track transparent objects, such as glass cups. Moreover, the benefits of motion refinement may be limited when severe occlusions leave insufficient reliable local support or when local deformations cannot be well approximated by rigid motion.

\section*{LLM Usage Statement}
We used OpenAI ChatGPT for experimental planning and language editing, and OpenAI Codex for environment
setup, code development, and debugging.The authors reviewed and verified all outputs and take full responsibility for the methodology, results, and conclusions.

{
    \small
    \bibliographystyle{ieeenat_fullname}
    \bibliography{main}
}

\clearpage
\setcounter{page}{1}
\maketitlesupplementary

\appendix


\section{Implementation Details}

\label{sec:supp_training_data}

\noindent\textbf{3D Trajectory Construction.}
To construct a training corpus of temporally consistent 3D trajectories for hand-object interactions, we utilize RGB videos, camera parameters, parametric hand models, object CAD models, and frame-wise motion annotations from HOI4D~\cite{liu2022hoi4d}, TACO~\cite{liu2024taco}, and DexYCB~\cite{chao2021dexycb}. We convert these heterogeneous annotations into a unified representation of persistent 3D surface-point trajectories.

For objects, we perform a one-time surface sampling on the canonical CAD meshes, with sampling probabilities proportional to triangle areas. Each sampled surface anchor is represented by a fixed triangle index and barycentric coordinates. We then propagate these anchors through the frame-wise object poses to obtain complete 3D trajectories with persistent point identities. For hands, we establish temporal correspondences using the fixed topology of the MANO\cite{mano} model, retaining 778 vertex identities for each modeled hand. The 3D trajectories are obtained by tracking the same vertex indices across frames. This procedure directly establishes temporal correspondences from parametric models and structured motion annotations, without requiring frame-wise nearest-neighbor matching or ICP registration.

\noindent\textbf{Visibility and Quality Control.}
We maintain separate annotations for trajectory validity and visibility. Validity indicates whether the original structured annotations and their geometric transformations are reliable, while visibility is determined through depth ordering of the complete hand-object meshes and camera-frustum checks. For datasets providing RGB-D observations and segmentation annotations, we additionally perform observation-consistency checks using depth and segmentation information.

Importantly, surface points that become occluded or move outside the camera view retain their valid 3D trajectories, enabling supervision even when direct visual observations are unavailable. Frames or points with unreliable annotations or geometric transformations are excluded from supervision using frame-level or point-level validity masks. Quality control includes coordinate-system and scale verification, 3D-to-2D projection consistency, depth residual checks, segmentation overlap, intra-part rigid-motion consistency, and coordinate-transformation round-trip checks within the training data pipeline. These procedures help reduce inconsistencies introduced by heterogeneous dataset annotations.

\noindent\textbf{Training Clip Sampling and Distribution.}
To cover hand-object interactions over different temporal
spans, we construct training clips of 16, 32, and 48 frames
from the unified trajectory corpus, resulting in a total of
11,358 clips. Table~\ref{tab:supp_training_distribution}
summarizes the distribution of training clips across
datasets and sequence lengths.

The three datasets provide complementary interaction
scenarios: HOI4D covers rigid and articulated object
manipulation, TACO includes diverse bimanual interactions
involving tools and target objects, and DexYCB supplements
hand grasping and object manipulation scenarios.
To prevent data leakage caused by overlapping clips,
we partition training and evaluation data at the
source-sequence level rather than the clip level.

\begin{table}[t]
    \centering
    \caption{Distribution of training clips across datasets
    and sequence lengths. Dataset Share denotes the
    proportion of clips from each dataset in the full
    training corpus, while the percentages for 16, 32,
    and 48 frames are computed within each dataset.}
    \label{tab:supp_training_distribution}
    \resizebox{\columnwidth}{!}{
    \begin{tabular}{lcccc}
        \hline
        Dataset & Share (\%) & 16 Frames (\%) &
        32 Frames (\%) & 48 Frames (\%) \\
        \hline
        HOI4D  & 26.31 & 69.29 & 17.65 & 13.06 \\
        TACO   & 32.30 & 78.29 & 13.13 & 8.57 \\
        DexYCB & 41.38 & 55.36 & 29.57 & 15.06 \\
        \hline
    \end{tabular}
    }
\end{table}

\noindent\textbf{Training Query Sampling.}
During training, we sample 512 3D query points per frame, with 256 points from hands and 256 from objects. For object queries, 30\% of the points are sampled from CAD model edge regions to improve the coverage of object boundaries. For each query, the source time $t_{\mathrm{src}}$, target time $t_{\mathrm{tgt}}$, and camera reference time $t_{\mathrm{cam}}$ are uniformly sampled from the frame indices of the training clip. Additionally, we enforce $t_{\mathrm{cam}} = t_{\mathrm{tgt}}$ for 30\% of the queries, encouraging the model to learn 3D position prediction in the target frame's own camera coordinate system.

\section{Implementation Details of Motion-Guided Trajectory Refinement}
\noindent\textbf{Local Support Construction.}
For each input video clip, we sample up some support points from the first-frame segmentation masks. Before sampling, mask erosion and depth-consistency checks are applied to exclude boundary regions and unreliable depth observations. We then sample support points in the 2D image space to achieve a relatively uniform spatial distribution. Using DA3-predicted 3D coordinates, we select the eight nearest neighbors with the same hand or object semantic label for each support center, and keep these neighborhood associations fixed throughout the clip. The complete 3D trajectories of all support points are predicted by the frozen base tracking network.

\noindent\textbf{Motion Association and Trajectory Correction.}
For each query point, we select up to four local motion bases from nearby support centers with the same semantic label and predict their association weights based on spatial proximity and query features. For a given query, these weights remain fixed across target timestamps. We obtain the motion candidate position by combining the local motion bases in the SE(3) Lie algebra using a weighted sum, with the source-time 3D position predicted by the base tracker as the starting point for motion propagation. Finally, a learnable gate fuses the motion candidate with the original prediction, while the magnitude of the 3D correction residual is bounded.

\section{Long-Sequence reconstruction Evaluation}

We conduct long-sequence evaluation on the ARCTIC dataset using a subset of 50 source sequences, each containing 150 consecutive frames at the original temporal sampling interval. For feed-forward 4D methods, we adopt a selection-based reprojection chaining strategy, where the overlapping frame with the best depth consistency is selected for each point to propagate trajectories across windows. SpaTrackerV2 uses its sliding-window inference mode, while TrackEverything retains its native 16-frame tracker and employs a geometric frontend with 60-frame chunks and 30-frame overlaps.

\begin{table}[h]
    \centering
    \caption{
    \textbf{Long-sequence reconstruction comparison on ARCTIC.}
    We evaluate different methods on 150-frame sequences
    from ARCTIC. EPE and EPE-Inv are reported in mm,
    while APD-M is reported in \%.
    Bold and underlined values indicate the best and
    second-best results, respectively.
    }
    \label{tab:arctic_long_150}
    \resizebox{\columnwidth}{!}{
    \begin{tabular}{lccc}
        \hline
        \textbf{Method} &
        \multicolumn{3}{c}{\textbf{ARCTIC (150 Frames)}} \\
        \cline{2-4}
        & EPE$\downarrow$
        & EPE-Inv$\downarrow$
        & APD-M$\uparrow$ \\
        \hline
        \multicolumn{4}{l}{\textbf{3D Point Tracking}} \\
        TrackEverything~\cite{jain2026trackeverything}
            & 106.721 & 122.047 & 19.845 \\
        SpaTrackerV2~\cite{xiao2025spatialtrackerv2}
            & \underline{100.951}
            & \underline{116.932} & 18.035 \\
        \hline
        \multicolumn{4}{l}{\textbf{Feed-Forward 4D}} \\
        Point4D~\cite{point4d}
            & 116.073 & 128.259 & 19.161 \\
        Open-D4RT$^{*}$~\cite{zhang2026efficiently}
            & 120.374 & 137.757 & \underline{20.254} \\
        OmniX~\cite{jiang2026omnix}
            & 164.467 & 195.771 & 12.909 \\
        SM4RT~\cite{lin2026sm4rt}
            & 145.706 & 174.725 & 15.336 \\
        V-DPM~\cite{V-DPM}
            & 126.467 & 141.424 & 17.742 \\
        Any4D~\cite{karhade2026any4d}
            & 164.030 & 195.374 & 12.600 \\
        \hline
        \textbf{HO4RT (Ours)}
            & \textbf{92.785}
            & \textbf{111.137}
            & \textbf{21.789} \\
        \hline
    \end{tabular}
    }
\end{table}

\begin{figure}[h]
    \centering
    \includegraphics[width=\linewidth]{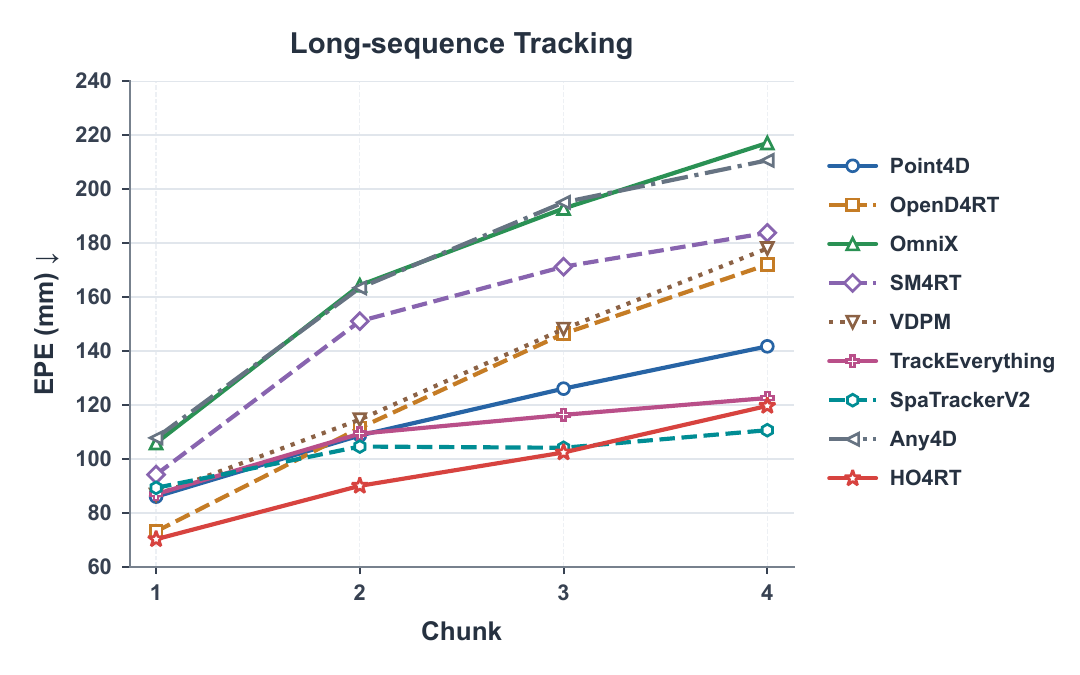}
    \caption{
\textbf{Long-sequence tracking performance across temporal chunks on ARCTIC.}
We report the EPE (mm) of different methods across four
temporal chunks of 150-frame sequences.
Tracking errors generally increase as the sequence
progresses, while HO4RT achieves the lowest EPE
in the first three chunks and remains competitive
in the final chunk.
The first-chunk results differ from the 48-frame
evaluation reported in the main paper due to
differences in trajectory alignment, scale
normalization, and camera coordinate transformations
under the long-sequence evaluation protocol.
}
    \label{long_sequence_chunk_epe}
\end{figure}

\noindent\textbf{Long-Sequence Tracking Results.}
As shown in Table~\ref{tab:arctic_long_150},
HO4RT achieves the best performance across all three
metrics. Although tracking errors generally increase
as the sequence progresses, HO4RT achieves the lowest
EPE in the first three temporal chunks and remains
competitive in the final chunk, demonstrating its
effectiveness in long-sequence hand-object tracking.

\begin{table*}[!t]
\centering
\caption{
\textbf{Cross-dataset component ablation on ADT and ARCTIC.}
All results use 48-frame sequences.
EPE-Inv denotes EPE on invisible points with valid 3D ground truth.
EPE metrics are in mm and APD scores in \%.
The baseline is Point4D fine-tuned on our HOI training data.
\textbf{Bold} and \underline{underlined} indicate the best
and second-best results, respectively.
}
\label{tab:supp_cross_domain_ablation}

\begingroup
\setlength{\tabcolsep}{3.5pt}
\renewcommand{\arraystretch}{1.17}
\newcommand{\abOn}{\ensuremath{\checkmark}}
\newcommand{\abOff}{--}

\resizebox{\textwidth}{!}{%
\begin{tabular}{@{}ccc cccc cccc@{}}
\toprule[1.1pt]

\multicolumn{3}{c}{\textbf{Components}} &
\multicolumn{4}{c}{\textbf{ADT}} &
\multicolumn{4}{c}{\textbf{ARCTIC}} \\

\cmidrule(lr){1-3}
\cmidrule(lr){4-7}
\cmidrule(lr){8-11}

\shortstack[c]{\textbf{Entity-Aware}\\\textbf{Query}} &
\shortstack[c]{\textbf{Observation}\\\textbf{Refinement}} &
\shortstack[c]{\textbf{Motion}\\\textbf{Refinement}} &

EPE $\downarrow$ &
EPE-Inv $\downarrow$ &
APD-P $\uparrow$ &
APD-M $\uparrow$ &

EPE $\downarrow$ &
EPE-Inv $\downarrow$ &
APD-P $\uparrow$ &
APD-M $\uparrow$ \\

\midrule[0.8pt]

\abOff & \abOff & \abOff &
116.214 & 141.324 & 20.245 & 39.775 &
63.562 & 79.704 & 3.845 & 32.275 \\

\abOn & \abOff & \abOff &
108.884 & 136.953 & 21.814 & 39.702 &
62.716 & 79.776 & 3.950 & 32.494 \\

\abOff & \abOn & \abOff &
106.624 & 129.426 & 20.496 & 41.466 &
60.119 & 79.944 & 3.932 & \underline{34.120} \\

\abOn & \abOn & \abOff &
\underline{104.225} &
\underline{129.343} &
\underline{23.330} &
\underline{43.313} &
\underline{59.418} &
\underline{76.399} &
\underline{4.091} &
33.824 \\

\midrule[0.4pt]

\abOn & \abOn & \abOn &
\textbf{103.227} &
\textbf{129.336} &
\textbf{25.267} &
\textbf{44.633} &
\textbf{58.913} &
\textbf{74.389} &
\textbf{4.144} &
\textbf{34.227} \\

\bottomrule[1.1pt]
\end{tabular}%
}

\endgroup
\vspace{-2mm}
\end{table*}

\section{Rigid-Object Deformation Analysis}
\label{sec:supp_rigid_deformation}

\noindent\textbf{Metric and Evaluation Protocol.}
Beyond point-wise tracking accuracy, we further adopt
the von Mises deformation score (VM) to evaluate
the preservation of rigid-object geometry.
Following SM4RT~\cite{lin2026sm4rt}, we first estimate an optimal affine
transformation $F$ between the predicted source and
target point clouds of each rigid object.
We then compute the Green--Lagrange strain tensor
$E=(F^\top F-I)/2$ and its deviatoric component
$E'=E-\mathrm{tr}(E)I/3$.
The von Mises equivalent strain is defined as
\begin{equation}
    \epsilon_{\mathrm{VM}} =
    \sqrt{\frac{2}{3}\|E'\|_F^2}.
\end{equation}
A lower VM indicates less non-rigid deformation in
the predicted trajectories.
We evaluate rigid objects from HOI4D and TACO.
For TACO, only moving objects in the two-object
interaction scenes are considered.

\begin{table}[h]
\centering
\caption{
Ablation study on rigid-object deformation.
We evaluate the von Mises deformation score (VM)
on rigid objects from HOI4D and TACO.
For TACO, only moving objects are evaluated in
two-object interaction sequences.
The baseline is Point4D fine-tuned on our HOI training data.
Lower VM indicates better preservation of rigid-object geometry.
\textbf{Bold} and \underline{underlined} indicate the best
and second-best results, respectively,
based on unrounded scores.
}
\label{tab:supp_vm_ablation}

\begingroup
\setlength{\tabcolsep}{3.5pt}
\renewcommand{\arraystretch}{1.17}
\newcommand{\abOn}{\ensuremath{\checkmark}}
\newcommand{\abOff}{--}

\resizebox{\columnwidth}{!}{%
\begin{tabular}{@{}ccc cc@{}}
\toprule[1.1pt]

\multicolumn{3}{c}{\textbf{Components}} &
\multicolumn{1}{c}{\textbf{HOI4D}} &
\multicolumn{1}{c}{\textbf{TACO}} \\

\cmidrule(lr){1-3}
\cmidrule(lr){4-4}
\cmidrule(lr){5-5}

\shortstack[c]{\textbf{Entity-Aware}\\\textbf{Query}} &
\shortstack[c]{\textbf{Observation}\\\textbf{Refinement}} &
\shortstack[c]{\textbf{Motion}\\\textbf{Refinement}} &

VM $\downarrow$ &
VM $\downarrow$ \\

\midrule[0.8pt]

\abOff & \abOff & \abOff &
0.155 & 0.232 \\

\abOn & \abOff & \abOff &
0.151 & \underline{0.218} \\

\abOff & \abOn & \abOff &
0.154 & 0.238 \\

\abOn & \abOn & \abOff &
\underline{0.143} & 0.218 \\

\midrule[0.4pt]

\abOn & \abOn & \abOn &
\textbf{0.140} & \textbf{0.216} \\

\bottomrule[1.1pt]
\end{tabular}%
}

\endgroup
\vspace{-2mm}
\end{table}

\noindent\textbf{Ablation Results.}
As shown in Table~\ref{tab:supp_vm_ablation}, the full HO4RT model achieves the lowest VM on both datasets. Although observation refinement alone does not consistently reduce deformation, combining it with entity-aware queries improves structural preservation.
Local motion refinement further reduces VM, suggesting that same-entity motion support helps suppress non-rigid
distortions during tracking.

\section{Additional Ablation Studies}
\label{sec:supp_cross_domain_ablation}

\begin{figure*}[h]
    \centering
    \includegraphics[
        width=\textwidth,
        height=0.8\textheight,
        keepaspectratio
    ]{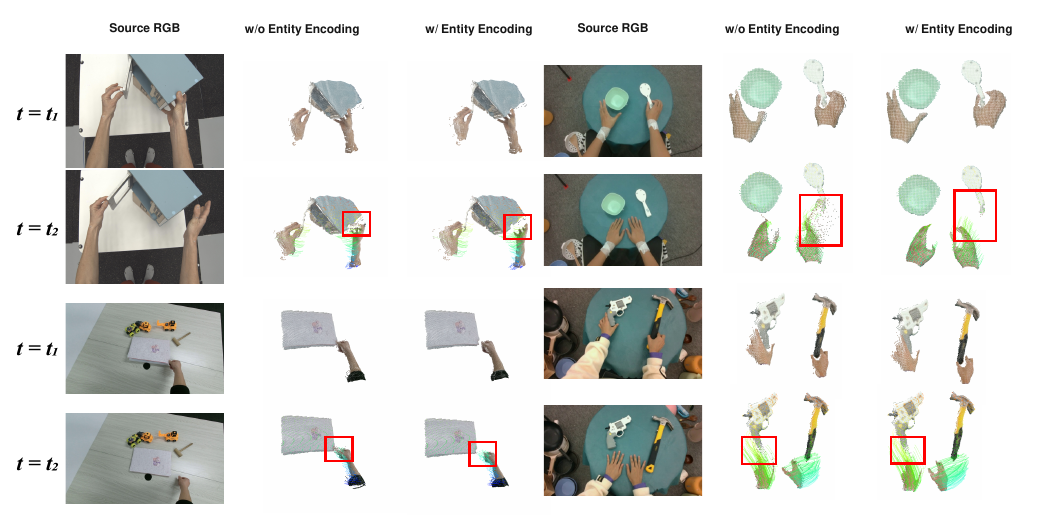}

    \caption{\textbf{Qualitative analysis of entity encoding.} For each example, we show RGB frames and predicted 3D trajectories with and without entity encoding at two timestamps. Red boxes highlight regions near hand–object interfaces as the hand moves away from the object. Without entity encoding, predictions exhibit more pronounced local point dispersion and geometric distortions. Adding entity encoding helps preserve clearer hand–object boundaries in these examples, suggesting reduced motion ambiguity between spatially adjacent hand and object points.
    }
    \label{ablationsuppl}
\end{figure*}

We conduct component ablations on the ADT and ARCTIC datasets to assess cross-dataset generalization.
As shown in Table~\ref{tab:supp_cross_domain_ablation}, entity-aware queries and observation refinement both reduce the baseline EPE, and their combination further improves overall tracking accuracy. Adding local motion refinement enables the full HO4RT model to achieve the best results across all evaluated metrics on both datasets.

Figure~\ref{ablationsuppl} further illustrates the effect of entity encoding on trajectory prediction.
In these interactions, the hand and object are initially
in contact or spatially close, but their motions diverge
as the hand moves away.
Without entity encoding, predictions exhibit more pronounced
local point dispersion and geometric stretching near
hand-object boundaries.
Adding entity encoding yields clearer spatial boundaries
between the hand and object in these regions.
Consistent with the quantitative gains, these observations
suggest that entity labels provide useful semantic conditioning
for the shared decoder, helping distinguish the motions of
adjacent hand and object points and reduce ambiguity in their
predicted trajectories as contact relationships change.

\section{Applications}

\begin{table}[h]
\centering
\caption{
Downstream applications on HOI4D and ARCTIC
using predicted 3D trajectories without
additional training.
RRE and MAE are in degrees; TRE and CDev-S
are in mm.
\textbf{Bold} and \underline{underlined}
indicate the best and second-best results.
}
\label{tab:downstream_applications}

\begingroup
\small
\setlength{\tabcolsep}{4pt}
\renewcommand{\arraystretch}{1.12}

\begin{tabular*}{0.94\columnwidth}
{@{\extracolsep{\fill}}lcccc@{}}
\toprule
& \multicolumn{3}{c}{HOI4D}
& ARCTIC \\
\cmidrule(lr){2-4}
\cmidrule(l){5-5}
& \multicolumn{2}{c}{Rigid 6-DoF}
& Laptop
& Contact \\
Method
& RRE$\downarrow$
& TRE$\downarrow$
& MAE$\downarrow$
& CDev-S$\downarrow$ \\
\midrule
Point4D
& 15.55 & 18.78 & 9.05 & 80.91 \\
V-DPM
& 17.34 & 20.44 & \textbf{8.34}
& 64.63 \\
OmniX
& \underline{14.97} & 20.48
& 10.96 & 107.47 \\
SM4RT
& 16.31 & 21.02
& 8.68 & 90.79 \\
Open-D4RT
& 17.60 & \underline{18.57}
& 13.84 & \underline{63.70} \\
Any4D
& 18.51 & 20.35 & 12.85 & 168.08 \\
\midrule
HO4RT (Ours)
& \textbf{14.09}
& \textbf{16.52}
& \underline{8.46}
& \textbf{60.02} \\
\bottomrule
\end{tabular*}

\endgroup
\end{table}

To further demonstrate the utility of the predicted
3D trajectories, we evaluate HO4RT on three downstream
tasks without additional training.
On HOI4D~\cite{liu2022hoi4d}, we estimate rigid-object 6-DoF motion by
fitting rigid transformations to tracked surface
points, and recover laptop closing angles from the
relative motion between the base and lid.
Laptop-opening sequences are excluded because the
base is not visible in the first frame, leaving no
corresponding query points for estimating its motion.
On ARCTIC~\cite{fan2023arctic}, we evaluate sampled contact deviation
(CDev-S) on selected contact-rich sequences,
measuring the spatial distance between predicted
hand-object point pairs identified as contacts
in the ground truth.

\noindent\textbf{Results.}
As shown in Table~\ref{tab:downstream_applications},
HO4RT achieves the best performance in rigid-object
6-DoF motion estimation and sampled contact deviation,
while ranking second in laptop closing-angle estimation.
These results demonstrate the utility of HO4RT's
predicted trajectories for downstream hand-object
interaction analysis.

\section{Additional Results}

\begin{figure*}[h]
    \centering
    \includegraphics[
        width=\textwidth,
        height=0.8\textheight,
        keepaspectratio
    ]{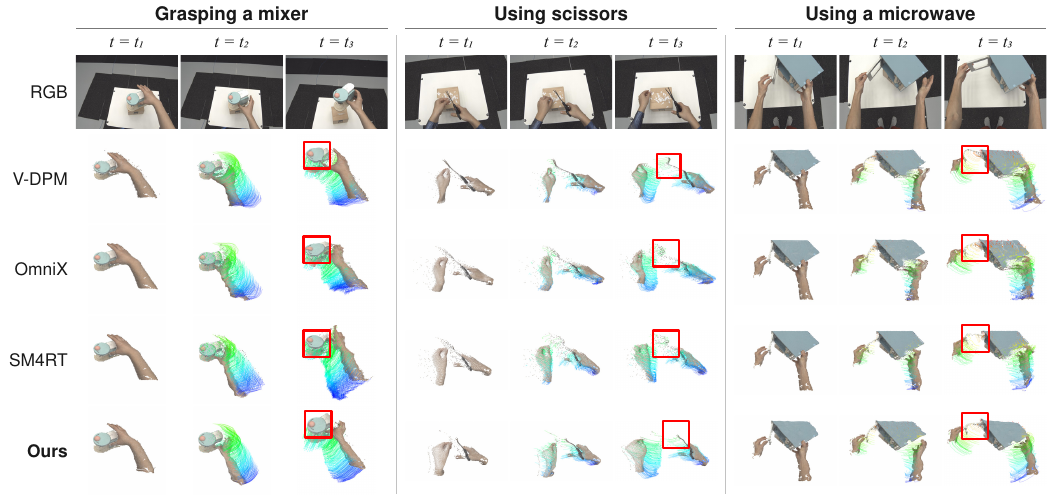}

    \caption{\textbf{Additional qualitative comparisons on ARCTIC~\cite{fan2023arctic} (I).}
We compare HO4RT with V-DPM~\cite{V-DPM}, OmniX~\cite{jiang2026omnix}, and SM4RT~\cite{lin2026sm4rt}
across three hand-object interaction scenarios:
grasping a mixer (left), using scissors (middle),
and using a microwave (right).
Each scenario shows RGB inputs and reconstructed
3D trajectories at three timestamps
($t_1$, $t_2$, $t_3$).
HO4RT produces more coherent hand-object geometry
and maintains consistent trajectories throughout
the interactions.
    }
    \label{compare_arctic1}
\end{figure*}

\begin{figure*}[h]
    \centering
    \includegraphics[
        width=\textwidth,
        height=0.8\textheight,
        keepaspectratio
    ]{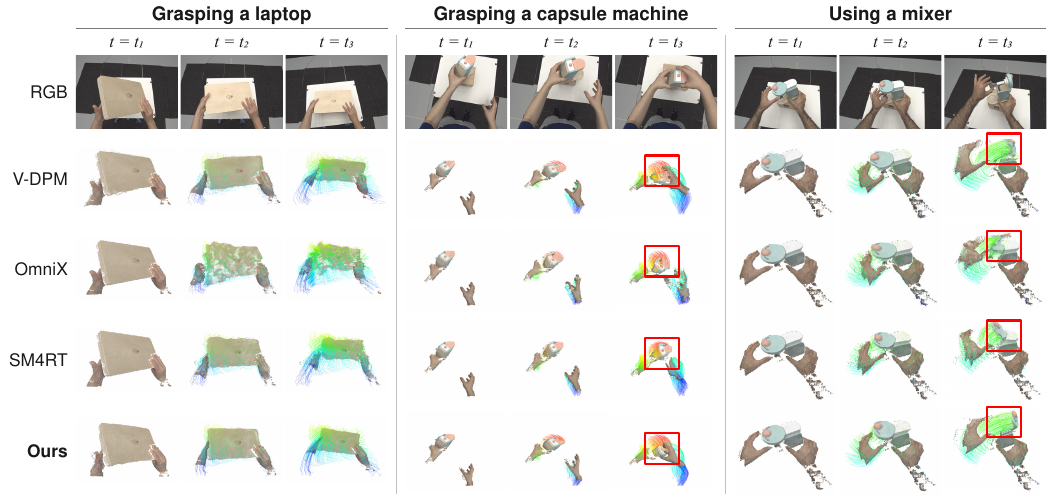}

    \caption{\textbf{Additional qualitative comparisons on ARCTIC~\cite{fan2023arctic} (II).}
We present additional comparisons across three
interaction scenarios: grasping a laptop (left),
grasping a capsule machine (middle), and
using a mixer (right).
Compared with V-DPM~\cite{V-DPM}, OmniX~\cite{jiang2026omnix}, and SM4RT~\cite{lin2026sm4rt},
HO4RT better preserves the local geometric
structures of hands and objects while producing
more coherent 3D trajectories across time.
    }
    \label{compare_arctic2}
\end{figure*}

\noindent\textbf{Qualitative Comparisons on ARCTIC.}
Figures~\ref{compare_arctic1} and~\ref{compare_arctic2}
show additional results on ARCTIC, including grasping,
tool use, and interactions with articulated objects.
The changing hand--object configurations and partial
occlusions make consistent 3D tracking challenging.
Across the three displayed timestamps, HO4RT generally
maintains more coherent hand and object structures,
whereas several baseline predictions exhibit more
noticeable point dispersion or geometric distortion.

\begin{figure*}[t]
    \centering
    \includegraphics[
        width=\textwidth,
        height=0.8\textheight,
        keepaspectratio
    ]{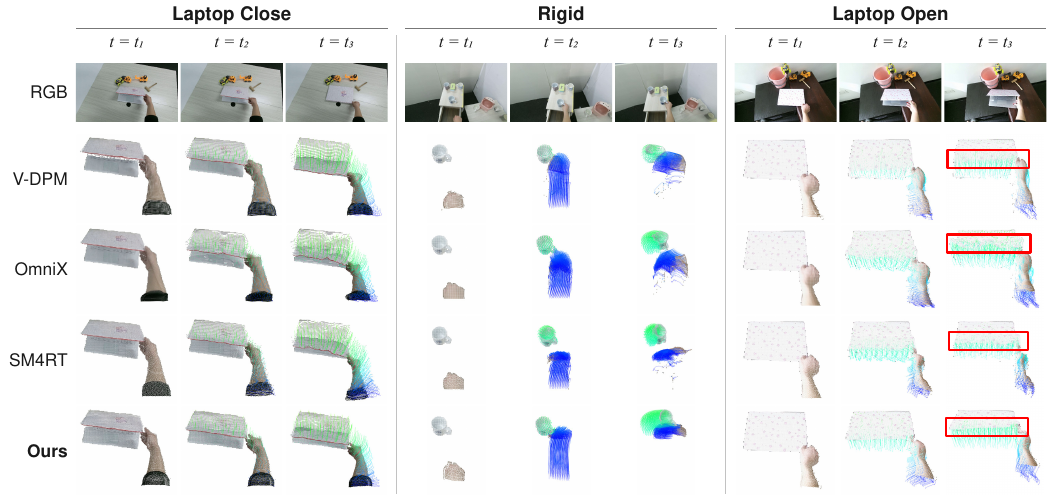}

    \caption{\textbf{Additional qualitative comparisons on HOI4D~\cite{liu2022hoi4d}.}
We compare HO4RT with V-DPM~\cite{V-DPM}, OmniX~\cite{jiang2026omnix}, and SM4RT~\cite{lin2026sm4rt}
across three hand-object interaction scenarios:
laptop closing (left), rigid-object interaction
(middle), and laptop opening (right).
The reconstructed 3D trajectories are visualized
at three timestamps ($t_1$, $t_2$, $t_3$).
HO4RT produces more coherent trajectories while
better preserving the geometric structures of
hands and objects during both articulated and
rigid motions.
    }
    \label{compare_HOI4D}
\end{figure*}

\noindent\textbf{Rigid and Articulated Motions on HOI4D.}
Figure~\ref{compare_HOI4D} compares laptop closing,
rigid-object interaction, and laptop opening.
Unlike rigid manipulation, laptop opening and closing
involve distinct motions of articulated parts.
HO4RT preserves comparatively coherent trajectories
in both cases, consistent with its local motion
refinement design, which does not assume a single
rigid transformation for an entire interaction.

\begin{figure*}[t]
    \centering
    \includegraphics[
        width=\textwidth,
        height=0.8\textheight,
        keepaspectratio
    ]{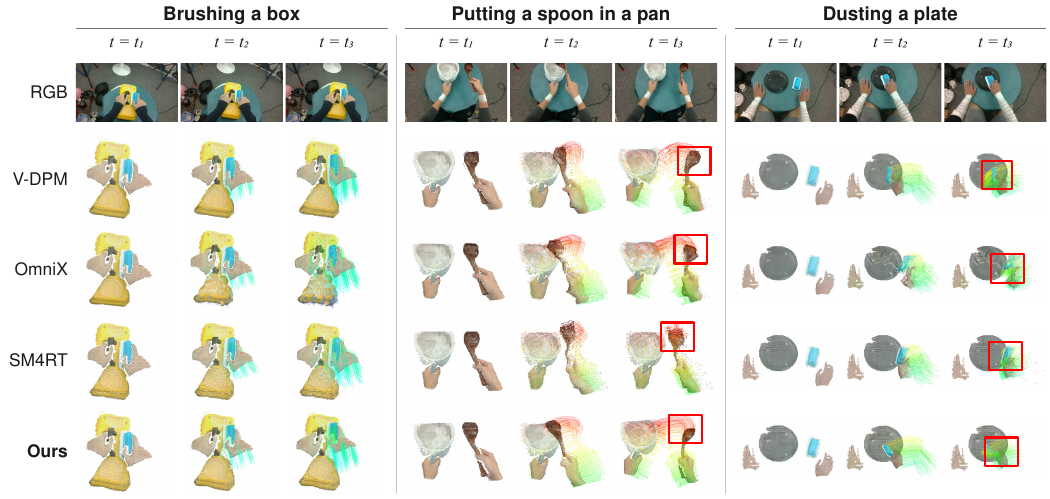}

    \caption{
\textbf{Additional qualitative comparisons on
TACO~\cite{liu2024taco} (I): two-object interactions.}
We compare HO4RT with V-DPM~\cite{V-DPM},
OmniX~\cite{jiang2026omnix}, and
SM4RT~\cite{lin2026sm4rt} in three scenarios:
brushing a box (left), putting a spoon in a pan
(middle), and dusting a plate (right).
Each scenario involves two interacting objects
in addition to the hands. RGB inputs and
predicted 3D trajectories are shown at three
timestamps ($t_1$, $t_2$, $t_3$).
HO4RT maintains comparatively coherent geometry
and temporal trajectories for the hands and
interacting objects.
}
    \label{compare_TACO1}
\end{figure*}

\begin{figure*}[!t]
    \centering
    \includegraphics[
        width=\textwidth,
        height=0.8\textheight,
        keepaspectratio
    ]{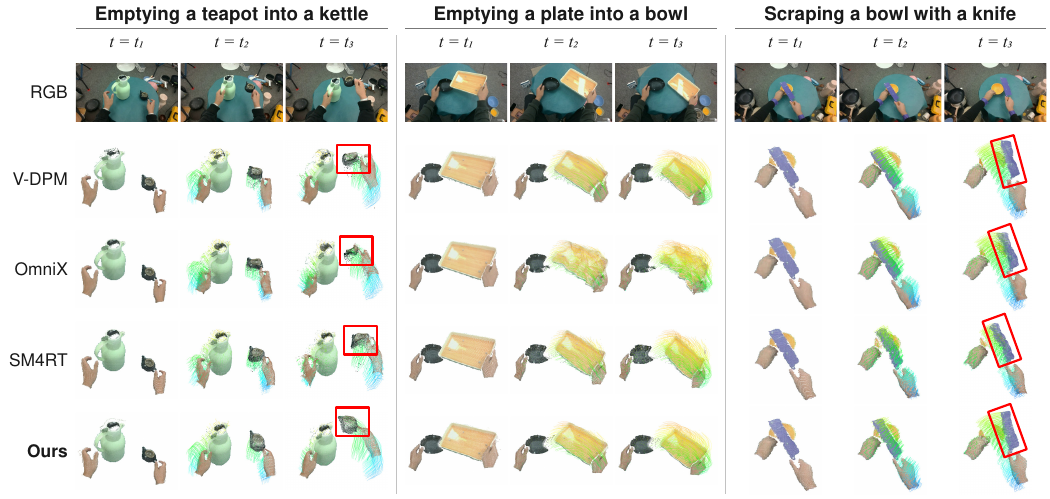}

\caption{
\textbf{Additional qualitative comparisons on
TACO~\cite{liu2024taco} (II): two-object interactions.}
We further compare HO4RT with V-DPM~\cite{V-DPM},
OmniX~\cite{jiang2026omnix}, and
SM4RT~\cite{lin2026sm4rt} in emptying a teapot
into a kettle (left), emptying a plate into a
bowl (middle), and scraping a bowl with a knife
(right). These actions involve relative motion
and contact between two objects.
RGB inputs and predicted 3D trajectories are
displayed at three timestamps ($t_1$, $t_2$, $t_3$).
HO4RT generally better preserves the geometric
structures and relative spatial arrangements
of the interacting entities over time.
}
    \label{compare_TACO2}
\end{figure*}

\noindent\textbf{Two-Object Interactions on TACO.}
Figures~\ref{compare_TACO1} and~\ref{compare_TACO2}
provide six qualitative comparisons on TACO, covering
brushing, placing, dusting, pouring or emptying, and
scraping actions. In contrast to the preceding examples,
these sequences explicitly involve interactions between
two distinct objects, such as a spoon and a pan or a
knife and a bowl, together with the manipulating hands.
The two objects may undergo different motions while
remaining spatially close or in contact, making it
important to preserve their individual geometries and
relative positions. In these examples, HO4RT generally
produces more coherent trajectories for the hands and
interacting objects over time. These results extend the
qualitative evaluation beyond isolated hand--object
manipulation to contact-rich two-object scenarios.

\begin{figure*}[!t]
    \centering
    \includegraphics[
        width=\textwidth,
        height=0.8\textheight,
        keepaspectratio
    ]{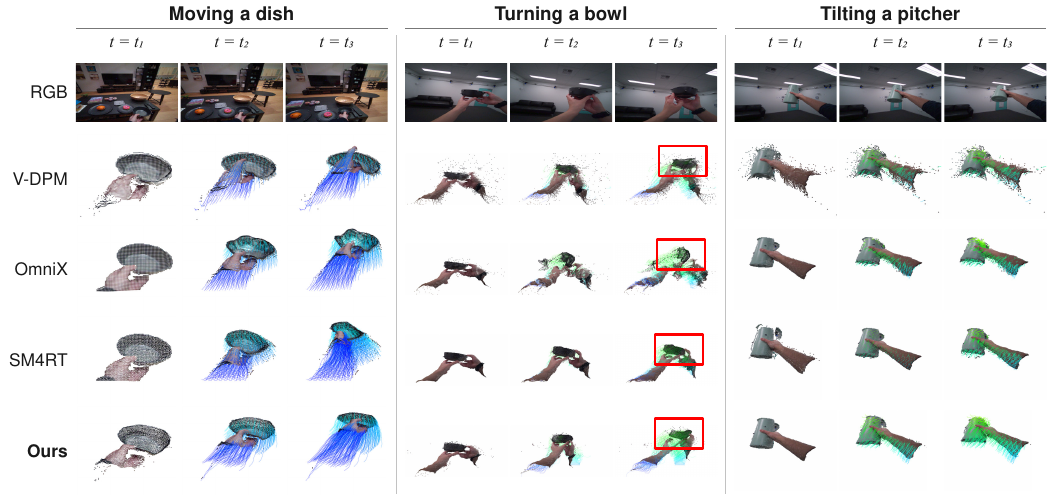}

\caption{
\textbf{Additional qualitative comparisons on ADT
~\cite{koppula2024tapvid,pan2023aria}.}
We compare HO4RT with V-DPM~\cite{V-DPM},
OmniX~\cite{jiang2026omnix}, and
SM4RT~\cite{lin2026sm4rt} 
across three hand-object interaction scenarios:
moving a dish (left), turning a bowl (middle),
and tilting a pitcher (right).
Each scenario shows RGB inputs and reconstructed
3D trajectories at three timestamps
($t_1$, $t_2$, $t_3$).
These interactions involve object translation,
rotation, and changes in hand-object configurations.
HO4RT produces more coherent 3D trajectories
with reduced point dispersion, better preserving
the geometric structures of hands and objects
throughout the interactions.
}
    \label{compare_ADT}
\end{figure*}

\noindent\textbf{Qualitative Comparisons on ADT.}
Figure~\ref{compare_ADT} presents additional
cross-dataset results involving object translation,
rotation, and changes in hand-object configurations.
HO4RT exhibits reduced point dispersion and maintains
more coherent 3D trajectories across timestamps.

\begin{figure*}[!t]
    \centering
    \includegraphics[
        width=\textwidth,
        height=0.8\textheight,
        keepaspectratio
    ]{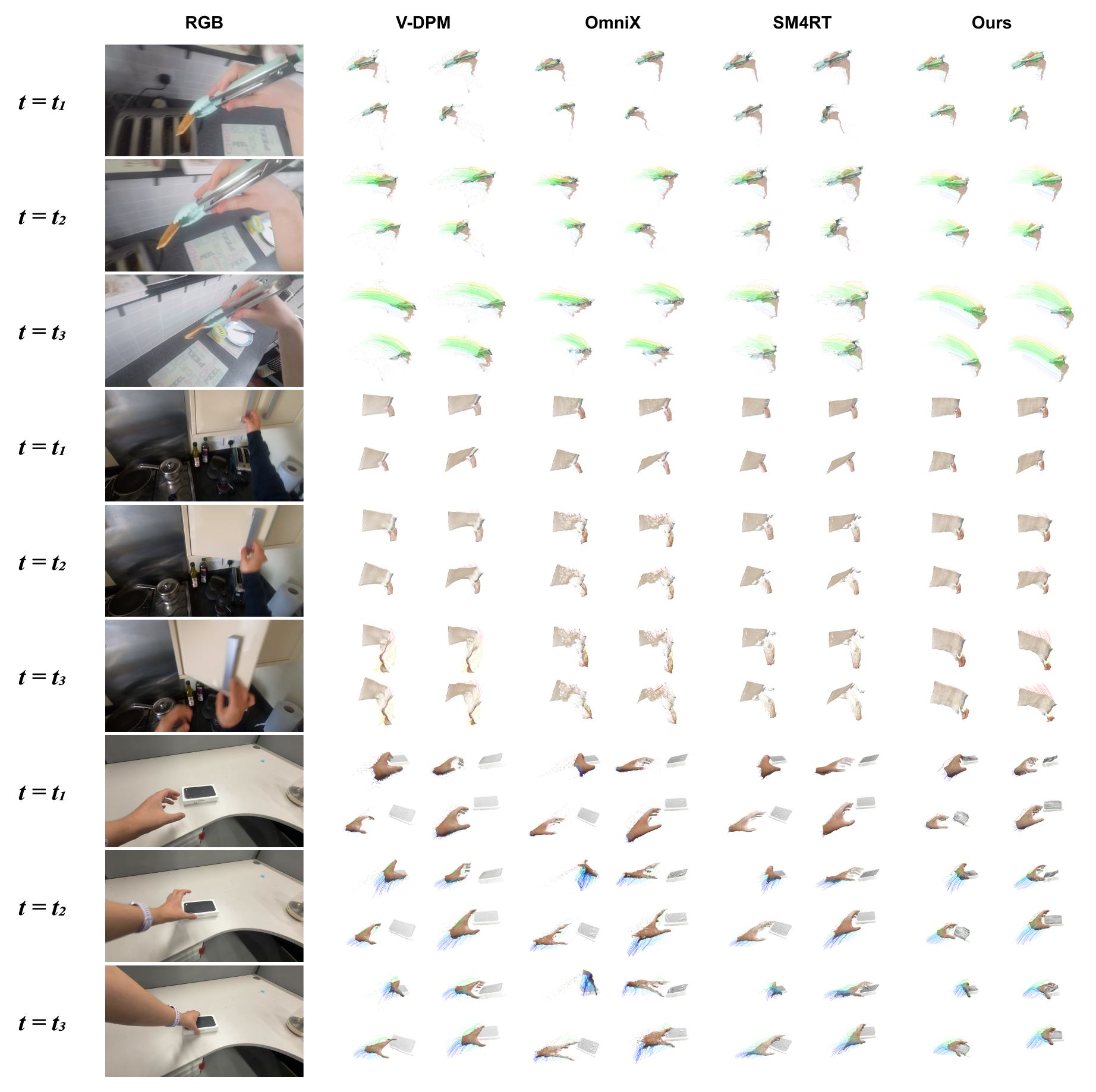}

    \caption{
    \textbf{Additional multi-view qualitative comparisons
of 3D hand-object trajectories.}
We compare HO4RT with V-DPM~\cite{V-DPM}, OmniX~\cite{jiang2026omnix}, and SM4RT~\cite{lin2026sm4rt}
across three interaction scenarios: tool manipulation
(top), articulated cabinet opening (middle), and
object grasping (bottom).
For each method, the reconstructed 3D trajectories
are visualized from two different viewpoints at
three timestamps ($t_1$, $t_2$, $t_3$).
Compared with existing methods, HO4RT produces
more coherent 3D reconstructions, better preserves
the local geometry of hands and objects, and
maintains more consistent trajectories across time.
    }
    \label{compare_mv}
\end{figure*}

\noindent\textbf{Multi-View Inspection of 3D Trajectories.}
Figure~\ref{compare_mv} renders the same predicted
trajectories from two viewpoints for tool manipulation,
articulated cabinet opening, and object grasping.
The viewpoints are used only for visualization and do
not constitute additional model inputs. The alternate
views help reveal spatial misalignment and point
scattering that may be less apparent in a single
projection. HO4RT exhibits comparatively consistent
3D structures across viewpoints and timestamps,
complementing the quantitative EPE, APD, and
rigid-object deformation evaluations.

\end{document}